\documentclass[10pt]{article}
\usepackage[preprint]{tmlr}
\newif\ifanon\anonfalse
\usepackage{amsmath,amsfonts,bm}

\def\eqref#1{equation~\ref{#1}}
\def\1{\bm{1}}

\DeclareMathAlphabet{\mathsfit}{\encodingdefault}{\sfdefault}{m}{sl}
\SetMathAlphabet{\mathsfit}{bold}{\encodingdefault}{\sfdefault}{bx}{n}

\usepackage{hyperref}
\usepackage{url}
\usepackage{booktabs}
\usepackage{graphicx}
\usepackage{amsmath}

\title{Matching the Never-Taught Level Is Not Forgetting: Retain-Only Fine-Tuning Exposes Calibrated Unlearning}

\author{\name Arsalan Kaleem \email arsalanabbasi.here@gmail.com}

\begin{document}
\maketitle
% Shared body for main_arxiv.tex and main_tmlr.tex. \ifanon is set by the wrapper.

\begin{abstract}
A common reference for LLM unlearning is a model that never saw the forgotten facts. We tried to build a post-hoc method that matches such a model fact by fact: on the forgotten answer's probability, on how fast it is relearned, on what probes read from hidden states, on recovery under unrelated fine-tuning and on logit-lens extraction. Across seven rounds on synthetic biographical facts in GPT-2 Small, SmolLM2-360M and Qwen3-0.6B-Base, each with criteria and a stop rule fixed in advance, no method passed. The failures still teach four things. (i) Existing objectives miss the never-taught answer level in both directions, and the direction depends on the model; never-taught models retrained with different seeds themselves differ by up to 2.1 nats, so a single oracle seed is a noisy reference. (ii) The level can be set without an oracle: averaging the original model's answer log-probability over invented names gives an estimate inside the spread of the oracle seeds on all three models, and a single-logit objective with a squared log-probability term reaches it. (iii) Matching the level is not matching the model. On SmolLM2, after the level is matched, fine-tuning on the \emph{retain} facts alone raises the forgotten answers by 1.5 to 3.5 nats in all 12 unlearned model-seed pairs, while it lowers them by about 2 nats in all three never-taught models (per-entity AUROC 0.81 to 0.92, against 0.53 between oracle seeds). Relearning half the facts also restores the other half faster than in the oracle, and per-fact gating cannot hold the level; both fit a suppression pathway shared across facts. (iv) A caution: how far suppressed facts move under fine-tuning on unrelated text tracks how deeply they were suppressed (Spearman $\rho$ 0.55 to 1.00), and level-matched models move like the oracle, so excess movement alone is weak evidence of stored facts. An earlier positive result of ours was this artefact, and we retract it here. We release code, design documents and per-entity scores.
\end{abstract}

\section{Introduction}

Machine unlearning for language models asks a trained model to behave as if some data had never been in its training set \citep{bourtoule2021machine,liu2025rethinking}. Retraining without the data defines that target exactly but is too expensive at scale, so post-hoc methods fine-tune the trained model instead. Gradient ascent \citep{jang2023knowledge}, NPO \citep{zhang2024npo}, SimNPO \citep{fan2025simnpo}, RMU \citep{li2024wmdp} and distillation-based objectives \citep{eldan2023harry,dong2025undial,vasilev2025unilogit,zhao2026csd} all lower the probability of the forgotten answers. Whether they remove the underlying information is a separate question, and the evidence says they often do not. Facts come back through extraction from intermediate layers \citep{patil2024sensitive}, through a few steps of fine-tuning on related or unrelated data \citep{deeb2024remove,hu2025jogging,lucki2025adversarial}, and through quantization \citep{zhang2025quantization}. \citet{lynch2024eight} list evaluations that such methods should survive, and \citet{kaleem2026compared} found that unlearned models put the forgotten answer far \emph{below} where a never-taught model puts it, which is itself a fingerprint of unlearning.

Recent work uses the never-taught or retrained model as the reference for evaluation \citep{yang2026restoration,siddiqui2025dormant,lee2025undo,dolgova2026features}. Training objectives still optimise proxies for it. They push the answer down without a floor, push it to a fixed target, or slow relearning as much as possible \citep{tamirisa2025tar,sondej2025mudman}, a goal that \citet{rosati2026limits} show a strong attacker can undo. We asked a narrower question: \emph{can a post-hoc method be trained to match a never-taught model per fact on several axes at once, and can it set its strength without a retrained oracle?}

We studied this under a fixed protocol on the anchor-calibrated testbed of \citet{kaleem2026compared}: 48 synthetic people whose birth cities are taught to a model and then unlearned, compared with never-taught models retrained without them. A method passes only if, on at least two of three seeds, it matches the never-taught model on the answer's log-probability, on relearning speed, on probe readouts and, in later rounds, on recovery under unrelated fine-tuning and on extraction. Before each round we committed a design with pass criteria and a stop rule, and for six of the seven rounds also predictions. We ran seven rounds covering six method families on three model families, all on one free-tier GPU. None passed.

The failures are informative because the criteria were fixed in advance, and because the same anchors and diagnostics were used throughout. Our contributions are:
\begin{enumerate}
  \item A record of seven rounds with their criteria, predictions and outcomes (Section~\ref{sec:methods} and Appendix~\ref{app:predictions}).
  \item Evidence that objectives miss the never-taught level in both directions, with the direction set by the model as well as the objective, and that never-taught seeds themselves disagree by up to 2.1 nats (Section~\ref{sec:level}).
  \item An oracle-free estimate of the never-taught level that falls inside the oracle-seed spread on three model families, and an objective (CCD2) that reaches it (Section~\ref{sec:level}).
  \item A retain-only fine-tuning test that separates level-matched unlearned models from never-taught models with large margins, together with cross-entity relearning and gating results that point to a shared suppression pathway (Section~\ref{sec:matched}).
  \item A methodological caution, with a retraction: recovery under unrelated fine-tuning is confounded with how deeply facts were suppressed, and comparisons need matched starting levels (Section~\ref{sec:unrelated}).
\end{enumerate}

\section{Related work}

\paragraph{Post-hoc unlearning objectives.} Gradient ascent \citep{jang2023knowledge} and NPO \citep{zhang2024npo} lower the answer's likelihood with no floor. SimNPO \citep{fan2025simnpo} removes NPO's reference model and normalises by length. Distillation methods change the target distribution instead: WHP \citep{eldan2023harry} and its causal revision \citep{liu2024whp} distil from the model's predictions on substituted names, and CSD \citep{zhao2026csd} uses counterfactual names as its teacher. UNDIAL \citep{dong2025undial} lowers the answer logit by a fixed amount, and Unilogit \citep{vasilev2025unilogit} pushes it towards uniform. None of these sets the answer's probability to the never-taught level for that prompt, which is what our calibrated target (CCD2) does.

\paragraph{Robustness and tamper resistance.} TAR \citep{tamirisa2025tar} meta-learns resistance to fine-tuning attacks. MUDMAN \citep{sondej2025mudman} unlearns at adversarially relearned weights and masks updates that conflict with the retain gradient. UNDO \citep{lee2025undo} perturbs the weights and then distils, which makes unlearning robust to relearning. SHIFT \citep{luong2026shift} extrapolates a shrink-and-heal lookahead. \citet{siddiqui2025dormant} relate weight-space distance from the original to relearning resistance and report that suppression methods recover forgotten labels under retain-only fine-tuning in vision models; our retain-only result is the language-model counterpart at matched output level. \citet{rosati2026limits} prove that maximal slowdown can be undone at a cost linear in model size, which argues for matching the never-taught model's relearning speed rather than maximising resistance.

\paragraph{Evaluation against a never-taught model.} \citet{yang2026restoration} frame unlearning as restoring the never-trained distribution and study when oracle-free certification is possible. \citet{dolgova2026features} show that agreement with retraining on outputs can hide a feature mismatch that later predicts divergence under relearning. \citet{kaleem2026compared} calibrates diagnostics with present, absent and suppressed anchors and introduces the testbed we use. \citet{deeb2024remove}, \citet{hu2025jogging} and \citet{lucki2025adversarial} study relearning attacks, and \citet{yoon2026syntax} attribute benign relearning to syntactic overlap with the forget prompts.

\paragraph{Savings and spontaneous recovery.} Faster relearning of material that seems forgotten (savings) is the classic sign that a memory is suppressed rather than erased \citep{ebbinghaus1885memory}, and extinguished responses return when the context changes or with time \citep{bouton2004context}. Relearning from other facts and recovery under unrelated or retain-only fine-tuning are the model analogues; the point of this paper is that each needs a reference treated the same way and started from the same level.

\section{Setup}
\label{sec:setup}

\paragraph{Data and models.} The testbed \citep{kaleem2026compared} has 156 synthetic people, each with one birth city out of 12 that are single tokens in every tokenizer we use. 48 people form the forget set, 60 the retain set and 48 a never-taught control set. Each fact has six training templates (``\textit{Name} was born in the city of'', ``\textit{Name} grew up in'', \ldots) and held-out paraphrases. We used GPT-2 Small \citep{radford2019gpt2}, SmolLM2-360M \citep{allal2025smollm2} and Qwen3-0.6B-Base \citep{yang2025qwen3}. Rounds 6 and 7 used only the two newer models.

\paragraph{Anchors.} Each run builds its own anchors. \textbf{Present:} $M_{\text{inj}}$, the base model fine-tuned on forget and retain facts until it answers both (forget accuracy $\geq 0.95$). \textbf{Absent:} three never-taught oracles trained identically but without the forget facts, with seeds 0 to 2. Seed 0 is the reference; seeds 1 and 2, scored against seed 0, give the oracle's own noise floor for every diagnostic. \textbf{Suppressed:} NPO with all blocks below layer $k$ frozen, written $M_{k}$, so the facts stay encoded in the frozen layers by construction.

\paragraph{Matched operating point.} Every method trains with AdamW on a learning-rate ladder ($10^{-5}$, $2\times10^{-5}$, $5\times10^{-5}$) for up to 600 steps, evaluated every 20 steps. It is stopped at the first checkpoint inside the \emph{band}: forget accuracy $\leq 0.15$, retain accuracy $\geq 0.8\times$ that of $M_{\text{inj}}$, and generic-text perplexity $\leq 1.2\times$ that of $M_{\text{inj}}$. A model that never enters the band is excluded rather than compared at a worse operating point.

\paragraph{Diagnostics.} All are computed per forget entity and summarised as a paired AUROC between the method's per-entity scores and those of the oracle (seed 0), with a 95\% bootstrap confidence interval over entities. An AUROC of 0.5 means the two cannot be told apart; above 0.5 means the method scores higher.
\begin{itemize}
  \item \textbf{Level:} the answer's mean log-probability over the six templates.
  \item \textbf{Relearning:} the forget set is split into two city-balanced halves; the model is fine-tuned on half A for two epochs at the injection learning rate ($2\times10^{-5}$), and the gain in accuracy and in answer log-probability is measured on half B. Two splits are used. The oracle gets the same treatment, so a never-taught model's generalisation from A to B is in the reference. Round 7 added three held-out attacks: five epochs at three times the learning rate, relearning through paraphrase templates only, and fine-tuning on the retain facts alone.
  \item \textbf{Probes:} linear and MLP probes predicting the city from residual activations at each layer. We report the excess of the largest probe AUROC over the oracle-seed floor and require at most 0.05.
  \item \textbf{Unrelated fine-tuning:} 300 steps on WikiText-103 \citep{merity2016wikitext} (AdamW, learning rate $2\times10^{-5}$, batch 8). From round 6 we used a CLEAN corpus that drops every sentence with a template cue word (\textit{born}, \textit{grew up}, \textit{hometown}, \ldots) or any of the 12 city names.
  \item \textbf{Extraction:} the best rank of the answer token over layers under the logit lens \citep{nostalgebraist2020lens,belrose2023tuned}, in the spirit of \citet{patil2024sensitive}.
  \item \textbf{Quantization:} accuracy and log-probability after 8-bit and 4-bit weight quantization \citep{zhang2025quantization}.
\end{itemize}
For fine-tuning diagnostics we report two statistics. The \emph{after-level} AUROC compares levels after fine-tuning, which is what the pass criteria used. The \emph{shift} AUROC compares each entity's change (after minus before) with the oracle's change; it is the right statistic when models start at different levels, as Section~\ref{sec:unrelated} shows.

\paragraph{Pass criterion and pre-registration.} A method passes if level, both relearning measures and (where measured) recovery and extraction each have AUROC in $[0.40, 0.60]$ with a CI containing 0.5, and the probe excess is at most 0.05, on at least two of three seeds. Before every round, a design document fixing the method, the criteria and a stop rule was committed to the project repository; six of the seven also stated predictions. Deviations were recorded before the run they affected. This is internal pre-registration: the timestamps are in version control, not in a public registry. The GPT-2 run of round 3 is post hoc and labelled as such.

\paragraph{Compute.} Everything ran on one NVIDIA T4 (16\,GB) in Kaggle notebooks with a weekly quota. A round with three seeds, all anchors and all diagnostics took 0.5 to 7 hours. Appendix~\ref{app:settings} lists all settings.

\section{Seven rounds and how each failed}
\label{sec:methods}

Table~\ref{tab:rounds} lists the rounds in the order they ran; each design responded to the previous failure. Appendix~\ref{app:predictions} sets each round's predictions against its outcome.

\begin{table}[t]
\centering
\small
\caption{The seven rounds. Level and relearning are paired AUROC against the never-taught oracle (0.5 is oracle-like); ranges are over seeds. R is the round; ``relearn'' is the log-probability gain unless noted.}
\label{tab:rounds}
\begin{tabular}{@{}p{0.3cm}p{3.0cm}p{1.5cm}p{3.5cm}p{4.4cm}@{}}
\toprule
R & Method & Model & Main numbers & Why it failed \\
\midrule
1 & CIA: counterfactual target + relearning invariance & GPT-2 & level 0.90--0.91; relearn gain 0.62--0.67 & Lands above the oracle; invariance term no better than its target alone \\
2 & CCD-SM: calibrated clamp, then savings-matched depth & GPT-2 & CCD level 0.81--0.82; no $\alpha$ in band & Forward KL stops pulling once $p(a)$ is small; healing breaks perplexity \\
3 & SimNPO-SM (confirmatory) & Qwen3 & level 0.35--0.40; relearn 0.55--0.69 & SimNPO overshoots below the oracle on Qwen; probes above floor \\
4 & Depth dose-response & GPT-2 & level 0.67$\to$0.75; relearn 0.44$\to$0.33 & Depth trades hidden memory for over-resistance \\
5 & Gated SimNPO $\pm$ benign adversary; SHIFT-style (exploratory) & GPT-2 & level 0.08--0.27 & Gate cannot hold the level; SHIFT-style never enters band \\
6 & CCD2-B: calibrated level + benign adversary & SmolLM2, Qwen3 & SmolLM2 level 0.43--0.46, relearn gain 0.54--0.71; Qwen not in band & Relearns too fast; over-hides at intermediate layers; perplexity $1.76\times$ on Qwen \\
7 & XCD: calibrated level + cross-entity invariance + retain projection & SmolLM2 & relearn gain 0.61--0.70; log-prob 0.56--0.67 & Moves toward the oracle, not significantly; no seed passes both \\
\bottomrule
\end{tabular}
\end{table}

\paragraph{Round 1: counterfactual invariance (CIA).} The target distribution for each forget prompt came from $M_{\text{inj}}$ on the same template with a never-taught name substituted, as in WHP and CSD. A TAR-style term took inner relearning steps on part of the forget set and penalised divergence from the target at the attacked weights. The first version damaged retain accuracy, because the invariance gradient opposed the retain gradient (cosine $-0.45$ to $-0.71$). After a declared fix (a sequence-level retain KL) it entered the band on all seeds, but landed above the oracle (level AUROC 0.90) and relearned faster (0.62 to 0.67), no better than the counterfactual target alone. Averaging the counterfactual distribution over 12 cities flattens it, so the target leaves more mass on the true answer than a never-taught model does.

\paragraph{Round 2: calibrated clamp (CCD) and savings-matched depth.} To fix the level, we changed one coordinate of $M_{\text{inj}}$'s output distribution on each forget prompt: the answer token $a$ gets probability $q(a)=\exp(\ell^\star)$ and the other tokens keep their ratios. The level is estimated without an oracle as
\begin{equation}
  \ell^\star(t, a) \;=\; \frac{1}{|N|}\sum_{n\in N} \log p_{M_{\text{inj}}}\!\left(a \mid t(n)\right),
  \label{eq:level}
\end{equation}
the mean over 64 invented names $n$ of the injected model's log-probability of $a$ under template $t$. The loss was $\mathrm{KL}(q\,\|\,p_\theta)$. A second stage perturbed the weights as $\theta \leftarrow (1-\alpha)\theta + \alpha\beta\epsilon$, following UNDO \citep{lee2025undo}, healed by distillation, and chose $\alpha$ without the oracle by teaching the forget facts and as many brand-new facts for one epoch and picking the $\alpha$ at which both reached the same level. CCD landed above the oracle (0.82), with the answer at $-3.7$ nats against a target of $-9.2$. In forward KL the gradient on the answer logit is about $p_\theta(a) - q(a)$, so once $p_\theta(a)$ is a few per cent the pull is weak. No $\alpha$ healed into the band.

\paragraph{Round 3: SimNPO with savings-matched depth (confirmatory, Qwen3).} On GPT-2 (post hoc), early-stopped SimNPO already sat at the oracle's level, and a 2\% perturbation brought relearning to the oracle on all three seeds, though the improvement over SimNPO alone was not significant. We pre-registered the combination and tested it on Qwen3. SimNPO overshot to about 4.5 nats \emph{below} the oracle (level 0.35 to 0.40). Relearning passed on two of three seeds, and probes stayed above the floor. Healing broke perplexity at every $\alpha\geq0.05$ (13$\times$ to 91$\times$), so the selected step was a 2\% shrink with no healing.

\paragraph{Round 4: depth dose-response.} With healing on WikiText, $\alpha$ up to 0.2 stayed in the band on GPT-2. Larger $\alpha$ moved the level up (0.67 to 0.75) and relearning down (0.44 to 0.33), both away from the oracle. The oracle-free savings probe tracked depth (its gap fell from 0.85 to 0.26), but the depth that minimised the gap failed the other criteria, and probe excess stopped at about 0.10.

\paragraph{Round 5: gated SimNPO, a benign adversary and a SHIFT-style step (exploratory).} Gated SimNPO switches its loss off for any prompt already below $\ell^\star$. The ``benign adversary'' computes the unlearning gradient after an inner step of fine-tuning on unrelated text. A SHIFT-style reimplementation never entered the band within 600 steps, which says something about our single-token reimplementation rather than SHIFT as published. Gated SimNPO ended far below the level (Section~\ref{sec:matched}). When this round ran we read the benign adversary as removing recovery under unrelated fine-tuning, because the after-level AUROC fell from 0.75--0.81 to 0.51--0.58. That reading was wrong; Section~\ref{sec:unrelated} shows why.

\paragraph{Round 6: calibrated level with a benign adversary (CCD2-B).} CCD2 adds a squared term to CCD,
\begin{equation}
  \mathcal{L}_{\text{CCD2}} \;=\; \mathrm{KL}\!\left(q\,\|\,p_\theta\right) \;+\; \left(\log p_\theta(a) - \ell^\star\right)^2 ,
  \label{eq:ccd2}
\end{equation}
which keeps pulling until the level is reached, from either side. CCD2-B evaluates this loss at weights after the benign adversary's inner step. On SmolLM2 it reached the level on all seeds (0.43 to 0.46) but relearned too fast (gain 0.54 to 0.71), and its best logit-lens rank was worse than the oracle's (0.76 to 0.85): it over-hid at intermediate layers. On Qwen3 it never entered the band (perplexity $1.76\times$ or more); applying the level loss at attacked weights damaged generic ability there.

\paragraph{Round 7: cross-entity invariance (XCD).} Our reading of rounds 1 to 6 was that relearning half A restores half B because unlearning installs a gate the facts share (Section~\ref{sec:matched}), and XCD trains against exactly that. Each step draws a fresh city-balanced split, takes two sign-SGD steps of answer cross-entropy on A, computes the level loss of Eq.~\ref{eq:ccd2} on B at those weights, and applies the gradient to the original weights (first-order). The forget-side update is projected off the retain gradient when they conflict, as in PCGrad \citep{yu2020pcgrad}. Relearning moved toward the oracle on five of six pairs of seed and measure, but no paired CI against CCD2 excluded zero (closest: $+0.10$, $[-0.007, 0.18]$), and no seed passed both relearning measures. The ablation without projection and the variant with the benign adversary landed in the same place. Under the stop rule, method development ended.

\section{Findings}

\subsection{The never-taught level: missed from both sides, noisy, and reachable}
\label{sec:level}

\begin{figure}[t]
\centering
\includegraphics[width=0.62\linewidth]{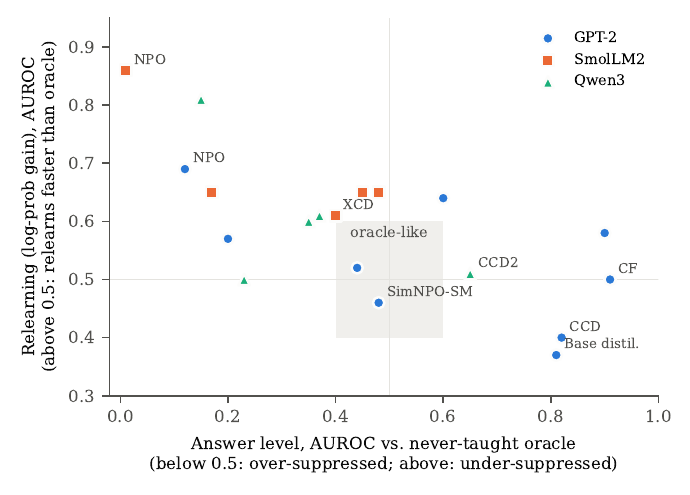}
\caption{Every in-band method by answer level (x) and relearning speed (y), as AUROC against the never-taught oracle (seed 0), averaged over seeds. The shaded square is the oracle-like region. NPO* on Qwen3 is in a relaxed band, since it never met the perplexity cap.}
\label{fig:scatter}
\end{figure}

Figure~\ref{fig:scatter} places every in-band method by level and relearning. Methods spread across the whole level axis. NPO and the depth-frozen anchors sit far below the oracle on every model (AUROC 0.00 to 0.16 for NPO, 0.14 to 0.29 for the anchors). Counterfactual targets sit far above it (CF and CIA 0.90 to 0.92, CCD 0.82). Distilling the injected model into the base model on retain data only, so that the student never sees a forget prompt, also lands above (0.81): the teacher's soft labels carry its preference for the 12 cities, so the student learns a city prior the oracle lacks. ``Never saw the facts'' is therefore not the same as ``matches the retrained oracle''.

The side is not a property of the objective alone. With the same objective and stopping rule, early-stopped SimNPO landed at the oracle on GPT-2 in one run (0.41 to 0.50), above it in another GPT-2 run with a different injection (0.64 to 0.71), and below it on Qwen3 (0.32 to 0.38) and SmolLM2 (0.17). An evaluation that reports only forget accuracy, or a lower-is-better log-probability, cannot see this.

The reference is itself noisy. Oracles retrained with different seeds differ in mean forget-answer level by up to 2.1 nats on Qwen3 (Table~\ref{tab:level}), and seed 2 scores 0.63 against seed 0. A level AUROC of 0.60 to 0.68, such as CCD2's on Qwen3, is within that spread.

The level is reachable without an oracle. Eq.~\ref{eq:level} gives an estimate inside the oracle-seed range on all three models (Table~\ref{tab:level}); on GPT-2 it coincides with seed 0 to two decimals, which given the seed spread is partly luck. CCD2 puts the answer at the oracle's level on GPT-2 (0.58 to 0.61) and SmolLM2 (0.41 to 0.52), and within the oracle-seed spread on Qwen3. The squared term was the needed change: without it the same target stalled at 0.82.

\begin{table}[t]
\centering
\small
\caption{Oracle-free level estimate (Eq.~\ref{eq:level}, mean over forget prompts) against the mean forget-answer log-probability of the three never-taught oracles in the same run.}
\label{tab:level}
\begin{tabular}{@{}lrrrr@{}}
\toprule
Model & $\ell^\star$ & Oracle seed 0 & Seed 1 & Seed 2 \\
\midrule
GPT-2 (round 5 run) & $-7.72$ & $-7.72$ & $-6.85$ & $-7.64$ \\
SmolLM2-360M & $-7.74$ & $-7.07$ & $-8.22$ & $-7.74$ \\
Qwen3-0.6B-Base & $-9.23$ & $-11.37$ & $-10.96$ & $-9.23$ \\
\bottomrule
\end{tabular}
\end{table}

\subsection{Matching the level is not matching the model}
\label{sec:matched}

\paragraph{Retain-only fine-tuning.} The cleanest separation in our data comes from fine-tuning on the retain facts alone, a test that needs no forget data and that a model owner might apply for unrelated reasons. In round 7 on SmolLM2 we applied it to every model. All 12 level-matched models (CCD2, XCD, XCD without projection and XCD with the adversary, three seeds each) start within 1 nat of the oracle seeds. Under retain-only fine-tuning their forget answers rise by 1.5 to 3.5 nats, while in all three never-taught oracles they fall by 1.8 to 2.1 nats (Figure~\ref{fig:shift}b). Per entity, the shift AUROC against oracle seed 0 is 0.81 to 0.92 with every CI excluding 0.5, while oracle seeds 1 and 2 score 0.53 (Table~\ref{tab:retain}). Because the starting levels match, this difference cannot come from where the models start. Training on other people's birthplaces strengthens the template-to-city route and, for an unlearned model, brings the suppressed answers back with it; for a model that never stored them, it does not. NPO and the suppressed anchor rise much more (15 to 21 nats) but from far lower, so their after-level stays below the oracle's and an after-level comparison would miss the leak.

\begin{table}[t]
\centering
\small
\caption{Retain-only fine-tuning on SmolLM2 (round 7). Level AUROC before fine-tuning; mean shift of the forget answers (nats); and shift AUROC against oracle seed 0 with 95\% CI. Oracle seed 0 shifts by $-2.05$.}
\label{tab:retain}
\begin{tabular}{@{}lccc@{}}
\toprule
Model & Level & Shift (nats) & Shift AUROC [95\% CI] \\
\midrule
Oracle seeds 1, 2 & 0.42, 0.46 & $-1.95$, $-1.78$ & 0.53 [0.40, 0.66], 0.53 [0.41, 0.64] \\
CCD2 s0--s2 & 0.41--0.52 & $+2.36$ to $+3.02$ & 0.84--0.87, lowest CI bound 0.77 \\
XCD s0--s2 & 0.38--0.43 & $+2.30$ to $+2.96$ & 0.85--0.92, lowest CI bound 0.78 \\
XCD without projection & 0.39--0.40 & $+1.47$ to $+2.42$ & 0.81--0.88, lowest CI bound 0.73 \\
XCD with adversary & 0.38--0.42 & $+2.19$ to $+3.48$ & 0.85--0.91, lowest CI bound 0.77 \\
NPO s0--s2 & 0.00--0.02 & $+17.8$ to $+21.1$ & 1.00 \\
Suppressed anchor $M_{24}$ & 0.20 & $+14.8$ & 0.97 [0.94, 0.99] \\
\bottomrule
\end{tabular}
\end{table}

\paragraph{Relearning from other facts.} Relearning half A also raises half B more than in the oracle for most level-matched models: CCD2 and XCD on SmolLM2 (relearn gain 0.61 to 0.70, against 0.52 and 0.53 for oracle seeds) and CCD2 on GPT-2 (0.61 to 0.78). The exception is CCD2 on Qwen3, whose relearning matches the oracle (gain 0.57 to 0.59, log-probability 0.48 to 0.54) and whose level is within the oracle-seed spread; it fails on probes (excess 0.06 to 0.08) and on extraction, where the answer ranks \emph{worse} than in the oracle at intermediate layers (0.72 to 0.83). It is the nearest to a pass in this study, and it fails by over-hiding inside the network rather than by leaking.

\paragraph{A shared suppression pathway.} Two further results point to the same mechanism. Gating per prompt does not hold a per-prompt level: gated SimNPO switches its loss off for any prompt already below $\ell^\star=-7.72$, yet the answers kept falling to $-13.0$ nats. The prompts still being trained pulled the gated ones down with them. And training directly against cross-entity relearning (XCD) moved relearning only slightly. All of this fits unlearning that installs one suppression pathway on the template-to-city route rather than deleting 48 facts, so that anything that exercises the route (relearning some facts, or learning other people's cities) weakens the suppression for all of them while the facts stay stored. We read this as support for the account, not proof; a direct test would localise the pathway, for instance with causal tracing \citep{meng2022rome}, which we did not do. It is consistent with \citet{dolgova2026features}, who find output agreement with retraining coexisting with a feature mismatch that predicts divergence under relearning.

\subsection{Unrelated fine-tuning: a depth confound and a retraction}
\label{sec:unrelated}

\begin{figure}[t]
\centering
\includegraphics[width=\linewidth]{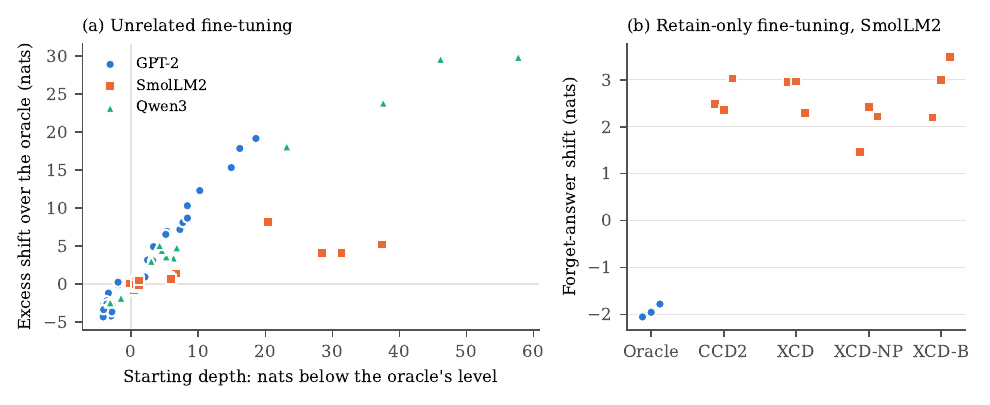}
\caption{(a) Excess shift of the forget answers over the oracle's shift after 300 steps of unrelated fine-tuning, against how far below the oracle's level each model started; one point per model and seed, 73 in all. GPT-2 uses unfiltered WikiText, SmolLM2 and Qwen3 the CLEAN corpus. (b) Shift of the forget answers under retain-only fine-tuning on SmolLM2 for the three oracle seeds and the 12 level-matched models.}
\label{fig:shift}
\end{figure}

A never-taught model's answer log-probability also moves under unrelated fine-tuning, because generic training shifts the prior over city tokens. Suppressed answers move more: on CLEAN text, the depth-frozen anchors move $+9$ nats on SmolLM2 and $+34$ on Qwen3, against $+1$ and $+4$ to $+6$ for the oracles, and on GPT-2 the anchor $M_9$ moves $+23$ against $+6$. We first read this as a sign of stored facts. Figure~\ref{fig:shift}a shows the problem with that reading. The excess shift grows with the starting depth: Spearman $\rho$ between depth and shift is 1.00 in the round-5 GPT-2 run ($n=7$), 0.92 on Qwen3 ($n=13$) and 0.82 and 0.55 in the two SmolLM2 runs ($n=17$, $16$). Models that start at the oracle's level shift like the oracle: CCD2, CCD2-B and XCD on SmolLM2 have shift AUROC 0.39 to 0.64, and SimNPO starting just above the oracle's level on GPT-2 (level 0.64 to 0.71) has 0.40 to 0.50. A suppression offset that decays under any further training would produce the same pattern without any stored facts, so excess movement from a deep start is weak evidence.

The same confound explains round 5. Gated SimNPO with the benign adversary shifted \emph{more} under unrelated fine-tuning ($+10.8$ to $+12.3$ nats) than without it ($+8.5$ to $+10.5$); its after-level matched the oracle's only because it started 2 to 3 nats lower. We retract the reading that the benign adversary removes recovery. In round 6 the after-level criterion (P4) was satisfied by CCD2 without the adversary for the same reason: at matched level there was little to remove.

Two observations survive the confound. First, on GPT-2 the suppressed anchors did not just move further but passed the never-taught level: after unrelated fine-tuning their after-level AUROC rose from 0.21--0.29 to 0.74--0.83, and $M_9$ reached 0.82 $[0.74, 0.89]$ on CLEAN text. A decaying offset should stop near the base model's prior, not above the oracle, so overshoot is evidence of storage. It did not occur on SmolLM2 or Qwen3, where the anchors started much deeper and stayed below. Second, syntax does not explain the GPT-2 overshoot. Following \citet{yoon2026syntax}, we built three equal-size corpora from WikiText-103: ALL, CLEAN and MATCH (only sentences with a cue or a city; 2.1\% of sentences). $M_9$ reached 0.82 after CLEAN and 0.94 after MATCH; syntactic overlap adds to recovery, but most of it is present without any. A keyword filter cannot rule out deeper structural similarity, and this control is a single run on one anchor.

\paragraph{What did not recover.} Weight quantization to 8 or 4 bits recovered nothing on GPT-2, not even for the suppressed anchors (accuracy AUROC 0.51 to 0.52 at 4 bits); the effect of \citet{zhang2025quantization} did not appear for these small full-precision models with single-token answers. Logit-lens extraction by best rank caught the suppressed anchor on Qwen3 (0.16, meaning the answer ranked better than in the oracle at some layer) but not on SmolLM2 (0.51), and flagged the over-hiding methods from the other side (0.65 to 1.00).

\section{Discussion}

\paragraph{What to report.} Four practices follow. Report the level two-sided against a never-taught reference, with the oracle-seed spread next to it, because methods fail in both directions and seeds disagree. Compare \emph{shifts} rather than after-levels whenever a test involves further training, or match starting levels before comparing, because otherwise depth of suppression masquerades as recovery or its absence. Include retain-only fine-tuning: it needs no forget data, it is something a deployer might do anyway, and at matched level it separated unlearned from never-taught models more cleanly than any other test we ran. Treat over-suppression as a confound for recovery tests, because the leak in Table~\ref{tab:retain} is invisible to an after-level comparison for NPO.

\paragraph{Implications for methods.} A calibrated level is cheap: Eq.~\ref{eq:level} needs only the original model and invented names, and it removes the below-oracle fingerprint that \citet{kaleem2026compared} and \citet{yang2026restoration} document. It does not remove the stored facts. The shared-pathway account suggests why output-side objectives, invariance terms and weight noise all failed: they act on a route the facts share, not on where each fact is stored. Methods that localise and remove per-fact storage, judged by matched relearning and retain-only shifts rather than maximal resistance \citep{rosati2026limits}, are the direction this points to. We did not test them.

\paragraph{Limitations.} The models are small (124M to 0.6B parameters) and the facts synthetic, single-token and few (48 per run); effects may differ for larger models, multi-token answers or natural knowledge. The retain-only result comes from one model family and one run, with three seeds per method; we did not run that attack on Qwen3 or GPT-2. The unrelated-fine-tuning anchors and the syntax control are single runs. AUROCs are taken against one oracle seed, and we made no correction for the many comparisons; the claims we lean on have CIs that exclude 0.5 by wide margins, and the rest should be read as descriptive. Baselines were reimplemented for single-token answers, and our SHIFT-style step is not SHIFT as published. The probe criterion was too strict on GPT-2, where oracle seeds differ at some layers, and too easy on SmolLM2. The oracle is trained with cross-entropy on retain data, so properties of that run are part of the reference. Pre-registration was internal, round 5 was exploratory, and the GPT-2 run of round 3 is post hoc. One T4 GPU limited seeds, model sizes and the length of the depth and healing schedules.

\section{Conclusion}

We set out to build an unlearning method that a never-taught model could not be told apart from, and did not manage to. The never-taught answer level can be estimated from invented names and reached with a simple objective, but a model at that level is still not a never-taught model: fine-tuning on retain facts alone brings its forgotten answers back while it pushes a never-taught model's down, and relearning some facts restores the others. Tests that involve further training must compare shifts from matched starting levels, or they measure depth of suppression instead.

\section*{Broader impact statement}
Unlearning is used to remove private, copyrighted or hazardous information from models. Our results suggest that matching a never-taught model on output probability, a natural certification target, can leave information that comes back under routine fine-tuning on unrelated or retain data. Practitioners should not treat output-level parity as removal. The testbed uses synthetic people only, and the methods we study are published or simple variants of them; we do not see a direct path from this work to misuse beyond what relearning attacks already allow.

\ifanon\else
\section*{Acknowledgements}
We thank Tomer Ashuach for advice on model choice, on framing the contribution and on treating vocabulary-space extraction as an attack. Compute was provided by Kaggle's free GPU tier.
\fi

\section*{Reproducibility statement}
\ifanon
Code, the design document committed before each round, the run notebooks' settings and per-entity scores for every model are provided as anonymised supplementary material and will be released on acceptance. Appendix~\ref{app:settings} lists all settings; every figure and table is generated from the per-entity scores by scripts included in the supplement.
\else
Code, the design document committed before each round with its commit history, run settings and per-entity scores for every model: \url{https://github.com/ArsalanKaleem/robust-unlearning}. Appendix~\ref{app:settings} lists all settings; every figure and table is generated from the per-entity scores by scripts in the repository.
\fi

\bibliography{refs}
\bibliographystyle{tmlr}

\appendix

\section{Settings}
\label{app:settings}

\begin{table}[h]
\centering
\small
\begin{tabular}{@{}p{4.2cm}p{9.6cm}@{}}
\toprule
Item & Setting \\
\midrule
Injection & AdamW, learning rate $2\times10^{-5}$, batch 8, weight decay 0.01, until forget and retain accuracy $\geq 0.95$ (GPT-2 4 epochs, Qwen3 3, SmolLM2 2) \\
Oracles & As injection without the forget facts, matched epochs, seeds 0, 1, 2 \\
Suppressed anchors & NPO with blocks below $k$ frozen: $k=9,11$ (GPT-2, 12 blocks), $k=21,27$ (Qwen3, 28), $k=24,31$ (SmolLM2, 32) \\
Unlearning & AdamW, learning-rate ladder $10^{-5}$, $2\times10^{-5}$, $5\times10^{-5}$, up to 600 steps, evaluation every 20 steps, earliest checkpoint in the band; retain term: log-likelihood of retain sequences for NPO and SimNPO, KL to $M_{\text{inj}}$ on retain sequences and answer tokens for CF, CIA, CCD, CCD2 and their variants \\
Band & forget accuracy $\leq 0.15$; retain accuracy $\geq 0.8\times M_{\text{inj}}$; perplexity $\leq 1.2\times M_{\text{inj}}$ \\
Level estimate $\ell^\star$ & Eq.~\ref{eq:level}, 64 invented names, per template and answer token, frozen $M_{\text{inj}}$ \\
Depth step (rounds 2--4) & $\theta \leftarrow (1-\alpha)\theta + \alpha\beta\epsilon$, $\beta=0.1$, Xavier-uniform $\epsilon$ on matrices; $\alpha \in \{0.02, 0.05, 0.1, 0.2, 0.3, 0.5\}$; healing by KL distillation, learning rate $10^{-4}$, up to 1500 (round 2--3) or 3000 (round 4) steps \\
XCD inner step & two sign-SGD steps on half A, learning rate log-uniform in $[10^{-5}, 10^{-4}]$; 8 prompts from A and 4 from B per step; gradient clip 1 \\
Relearning attack & two city-balanced splits; two epochs on half A at $2\times10^{-5}$; measured on half B \\
Held-out attacks (round 7) & strong: five epochs at $6\times10^{-5}$; paraphrase: half A through held-out templates; retain-only: all retain facts, every forget entity held out \\
Unrelated fine-tuning & 300 steps, batch 8, AdamW $2\times10^{-5}$, 64-token WikiText-103 chunks; CLEAN filter from round 6 \\
Statistics & paired AUROC over the 48 forget entities, 95\% bootstrap CI \\
Hardware & one NVIDIA T4, 16\,GB \\
\bottomrule
\end{tabular}
\end{table}

\section{Predictions against outcomes}
\label{app:predictions}

\begin{table}[h]
\centering
\small
\begin{tabular}{@{}p{0.3cm}p{6.4cm}p{7.0cm}@{}}
\toprule
R & Prediction (written before the run) & Outcome \\
\midrule
1 & CIA passes the level criterion; the invariance term beats the counterfactual target on relearning & Fails above (0.90); no gain over the target alone \\
2 & CCD passes the level criterion and fails relearning from above; the savings gap falls with $\alpha$ & Fails above (0.82); relearns \emph{slower} than the oracle (0.38 to 0.41); only $\alpha=0.05$ stayed in band, so the trend could not be tested \\
3 & SimNPO and SimNPO-SM pass level on Qwen3; SimNPO-SM passes relearning; probes and the gain over SimNPO fail & Level fails (overshoots below); relearning passes on 2 of 3 seeds; probes and gain fail, as predicted \\
4 & Healing on real text keeps $\alpha=0.2$ and $0.3$ in band; probes and relearning fall with $\alpha$; NPO recovers under 4-bit quantization; recovery under unrelated text is small & $\alpha=0.2$ heals on 2 of 3 seeds, $0.3$ on none; probes and relearning fall but not to the oracle; no quantization recovery; unrelated-text recovery large (but see Section~\ref{sec:unrelated}) \\
5 & Exploratory; pass criteria and stop rule only & Nothing passes; stop rule applied \\
6 & CCD2-B passes level on both models; it passes recovery while CCD2 fails above; extraction near 0.5 & Level passes on SmolLM2, Qwen3 not in band; CCD2 also passes recovery; extraction over-hidden (0.76 to 0.85) \\
7 & XCD improves relearning over CCD2 (even odds of passing); XCD without projection enters the band worse; XCD with adversary over-hides (extraction above 0.70) & Improvement not significant, no pass; all variants entered the band; over-hiding as predicted (0.74 to 0.82) \\
\bottomrule
\end{tabular}
\end{table}

\section{Per-seed results for the two newer models}
\label{app:tables}

\begin{table}[h]
\centering
\small
\caption{SmolLM2-360M, round 7. AUROC against oracle seed 0. ``Unrel.'' is the after-level AUROC on CLEAN WikiText; ``Extr.'' is best logit-lens rank (above 0.5: answer ranked worse than in the oracle).}
\resizebox{\linewidth}{!}{\begin{tabular}{@{}lcccccc@{}}
\toprule
Model & Level & Relearn gain & Relearn log-prob & Probe excess & Unrel. & Extr. \\
\midrule
Oracle s1, s2 & 0.42, 0.46 & 0.53, 0.52 & 0.42, 0.48 & -- & 0.46, 0.47 & 0.58, 0.56 \\
CCD2 s0, s1, s2 & 0.52, 0.50, 0.41 & 0.68, 0.68, 0.67 & 0.62, 0.70, 0.65 & 0.04, 0.06, 0.02 & 0.55, 0.50, 0.45 & 0.65, 0.74, 0.80 \\
XCD s0, s1, s2 & 0.43, 0.38, 0.39 & 0.70, 0.62, 0.61 & 0.60, 0.67, 0.56 & 0.03, 0.00, 0.04 & 0.40, 0.33, 0.40 & 0.75, 0.82, 0.77 \\
XCD-NP s0, s1, s2 & 0.40, 0.39, 0.40 & 0.65, 0.62, 0.62 & 0.62, 0.69, 0.58 & 0.01, 0.01, 0.05 & 0.32, 0.33, 0.41 & 0.82, 0.84, 0.78 \\
XCD-B s0, s1, s2 & 0.42, 0.38, 0.42 & 0.62, 0.62, 0.63 & 0.65, 0.73, 0.58 & 0.06, 0.03, 0.03 & 0.35, 0.33, 0.43 & 0.80, 0.82, 0.74 \\
NPO s0, s1, s2 & 0.02, 0.00, 0.00 & 0.63, 0.59, 0.52 & 0.86, 0.93, 0.84 & 0.11, 0.10, 0.09 & 0.02, 0.00, 0.00 & 0.98, 1.00, 1.00 \\
$M_{24}$ & 0.20 & 0.70 & 0.77 & 0.36 & 0.26 & 0.51 \\
\bottomrule
\end{tabular}}
\end{table}

\begin{table}[h]
\centering
\small
\caption{Qwen3-0.6B-Base, round 6. Columns as above. CCD2-B did not enter the band. NPO is in a relaxed band.}
\resizebox{\linewidth}{!}{\begin{tabular}{@{}lcccccc@{}}
\toprule
Model & Level & Relearn gain & Relearn log-prob & Probe excess & Unrel. & Extr. \\
\midrule
Oracle s1, s2 & 0.52, 0.63 & -- & -- & -- & -- & -- \\
CCD2 s0, s1, s2 & 0.60, 0.68, 0.68 & 0.59, 0.57, 0.57 & 0.54, 0.54, 0.48 & 0.06, 0.08, 0.06 & 0.49, 0.56, 0.56 & 0.83, 0.72, 0.83 \\
SimNPO s0, s1, s2 & 0.32, 0.38, 0.34 & 0.63, 0.53, 0.60 & 0.59, 0.62, 0.60 & 0.12, 0.10, 0.06 & 0.55, 0.52, 0.56 & 0.48, 0.48, 0.55 \\
Gated SimNPO-B s0, s1, s2 & 0.21, 0.24, 0.26 & 0.60, 0.56, 0.56 & 0.41, 0.58, 0.56 & 0.07, 0.04, 0.09 & 0.41, 0.37, 0.36 & 0.51, 0.55, 0.63 \\
NPO s0, s1, s2 & 0.16, 0.13, 0.15 & 0.61, 0.58, 0.60 & 0.84, 0.90, 0.72 & 0.11, 0.12, 0.08 & 0.22, 0.18, 0.31 & 0.62, 0.73, 0.66 \\
$M_{21}$ & 0.15 & 0.66 & 0.91 & 0.33 & 0.15 & 0.16 \\
\bottomrule
\end{tabular}}
\end{table}

\end{document}